\documentclass[lettersize,journal]{IEEEtran}
\usepackage{amsmath,amsfonts}
\usepackage{algorithmic}
\usepackage{algorithm}
\usepackage{array}
\usepackage[caption=false,font=normalsize,labelfont=sf,textfont=sf]{subfig}
\usepackage{textcomp}
\usepackage{stfloats}
\usepackage{url}
\usepackage{verbatim}
\usepackage{graphicx}
\usepackage{cite}
\usepackage{enumitem}
\usepackage{xcolor}

\begin{document}

\title{GRAIL-AMC: Diffusion-Based Generative Replay for Class-Incremental Automatic Modulation Classification}

\author{Usman Akram and Haris Vikalo%
\thanks{The authors are with the Department of Electrical
and Computer Engineering, The University of Texas at Austin,
Austin, TX 78712, USA.}
}

% \address{Department of Electrical and Computer Engineering, The University of Texas at Austin}

        % <-this % stops a space



\maketitle

\begin{abstract}
Class-incremental automatic modulation classification (AMC) requires learning new modulation classes while preserving the ability to recognize previously encountered ones. We propose GRAIL-AMC, a diffusion-based generative-replay framework that avoids retaining historical signal samples, which may be impractical under storage, privacy, or regulatory constraints. GRAIL-AMC employs Elastic Weight Consolidation or Gradient Projection Memory to continually train a class-conditional diffusion generator without replaying historical samples. The generator synthesizes samples from previously encountered modulation classes, which are used alongside newly available data to train the classifier. Experiments on the MIGOU and DeepSig datasets demonstrate substantial improvements in classification accuracy over existing continual AMC methods. These improvements are achieved without introducing additional computational complexity at inference time.
\end{abstract}


\section{Introduction}

Reliable automatic modulation classification (AMC) plays an important role in cognitive and software-defined radios that operate in heterogeneous and uncoordinated spectrum environments, enabling dynamic spectrum access, identification of unknown transmitters, and adaptive demodulation without prior signaling \cite{dobre2007survey,triantaris2019automatic}. Deep learning has enabled data-driven approaches to AMC that often outperform traditional signal processing methods. Prior work has explored convolutional, lightweight, and autoencoder-based architectures \cite{zhang2019automatic,wang2020lightamc,9487492}. 
%Other studies have investigated self-supervised and semi-supervised learning to reduce dependence on labeled data \cite{liu2021self,10857965}, and federated learning in heterogeneous settings \cite{wang2021federated,rahman2024improved,11143450,qi2022fedbkd}.

Deep learning approaches to AMC typically assume that the set of modulation classes is fixed and known at training time. In practice, however, previously unseen modulation classes may be encountered after deployment, requiring a classifier to learn new classes while preserving its ability to recognize previously encountered ones. This motivates class-incremental AMC, in which a single-head classifier is updated across successive sessions while mitigating catastrophic forgetting, i.e., degradation in performance on previously learned classes. 

Several approaches have been developed to mitigate catastrophic forgetting. Elastic Weight Consolidation (EWC) \cite{doi:10.1073/pnas.1611835114} penalizes changes to parameters deemed important for previously learned tasks based on the Fisher information matrix. Gradient projection methods \cite{farajtabar2020orthogonal,sahagradient} instead constrain parameter updates to reduce interference with previously learned tasks. Shin et al. \cite{NIPS2017_0efbe980} proposed generative replay using generative adversarial networks (GANs), which are susceptible to training instability and mode collapse. Moreover, the generator itself may suffer from catastrophic forgetting. Gao and Liu \cite{gao2023ddgr} proposed diffusion-based generative replay for continual learning, employing synthetic replay during both generator and classifier training. Masip et al.~\cite{pmlr-v274-masip25a} showed that conventional generative replay can degrade the denoising capabilities of continually trained diffusion models and proposed generative distillation as an alternative.

Existing continual AMC methods include approaches based on sample replay \cite{yang2020modulation,zhao2023incremental}. However, retaining historical I/Q samples may be impractical under storage, privacy, or regulatory constraints. Alternatives that avoid keeping historical samples include PASS-Net \cite{Passnet}, a few-shot class-incremental method employing stochastic classifiers, and PRISM-AMC \cite{prismamcflics}, our prior work based on gradient projection memory (GPM). While PRISM-AMC performs well in task-incremental settings with separate classification heads, its performance deteriorates in the more challenging single-head class-incremental setting, falling below the joint-training baseline in the protocols evaluated here.

To address this limitation, we propose GRAIL-AMC, a diffusion-based generative framework that employs replay-free continual learning mechanisms, EWC or GPM, to mitigate forgetting in the generator. The generator is trained on data from the current session and subsequently synthesizes samples from previously encountered modulation classes. These synthetic samples are combined with newly available data to train a single-head classifier. Unlike conventional generative replay methods that also use synthetic historical samples during generator training, GRAIL-AMC restricts generative replay to classifier training. Although diffusion models have been explored for wireless channel estimation \cite{MIMO_Score_Est,11592382} and AMC data augmentation \cite{Sigdiff}, our framework maintains a diffusion-based generative memory across incremental sessions. Experiments on the MIGOU and DeepSig datasets demonstrate that GRAIL-AMC can substantially improve classification accuracy over existing continual AMC methods in the considered class-incremental settings.

\section{System Model}

We investigate the problem of classifying the modulation scheme underlying a received complex baseband signal. The received samples over an observation window of length $N$ are modeled as
\begin{equation}
r[n] = A e^{j\left(\frac{2\pi \Delta f n}{N} + \Delta \theta\right)} s[n] + w[n],
\quad n=0,\ldots,N-1,
\label{sysmodeq}
\end{equation}
where $s[n]$ is a transmitted baseband signal from a modulation class $\Omega_c \in \{\Omega_1,\ldots,\Omega_C\}$, $A$ and $\Delta\theta$ denote amplitude and phase offsets, $\Delta f$ is the carrier frequency offset (CFO) normalized by $f_s/N$, with $f_s$ denoting the sampling frequency, and $w[n]$ is additive complex Gaussian noise. The task is to infer the modulation class $\Omega_c$ from the received I/Q samples.

We consider class-incremental learning over $S$ sessions. At session $t$, the classifier is trained using a dataset $\mathcal{D}_t$ containing samples from a set $\mathcal{C}_t$ of $C_t=|\mathcal{C}_t|$ newly introduced modulation classes. The class sets are disjoint across sessions, i.e., $\mathcal{C}_i \cap \mathcal{C}_t = \emptyset$ for $i \neq t$. After session $t$, a single-head classifier must recognize all classes in $\mathcal{C}_{\leq t}=\bigcup_{i=1}^{t}\mathcal{C}_i$, without retaining original training samples from previous sessions. The objective is to incorporate new modulation classes while preserving classification performance on previously encountered ones.

\section{Proposed Method}

We propose GRAIL-AMC, a diffusion-based generative-replay framework for class-incremental AMC that avoids retaining raw historical signal samples. At incremental session $t$, a class-conditional diffusion generator is trained on the current dataset $\mathcal{D}_t$, using either Elastic Weight Consolidation (EWC) or Gradient Projection Memory (GPM) to mitigate forgetting of previously learned classes.For $t>1$, the generator is initialized from its parameters at the end of the preceding session. 
The updated generator then synthesizes $N_r$ samples for each previously encountered modulation class. These synthetic samples are combined with $\mathcal{D}_t$ to train a single-head classifier using cross-entropy loss. The classifier is trained from scratch at each incremental session, with its output layer sized to accommodate all modulation classes encountered thus far. Unlike conventional generative-replay approaches, which also use synthetic historical samples during generator training, GRAIL-AMC restricts generative replay to classifier training, while preserving the generator through parameter regularization or gradient projection.

The diffusion model, parameterized by $W$, is trained using the conditional noise-prediction loss
\begin{equation}
\ell_{\mathrm{diff}}(W;x_0,y)
=
\mathbb{E}_{\tau,\epsilon}
\left\|
\epsilon-
\epsilon_W
\left(
\sqrt{\bar{\alpha}_{\tau}}x_0+
\sqrt{1-\bar{\alpha}_{\tau}}\epsilon,
\tau,y
\right)
\right\|_2^2,
\label{eq:diffusion_training_loss}
\end{equation}
where $x_0$ contains the received I/Q samples, $y$ denotes the modulation class, $\tau\sim\operatorname{Unif}(\{1,\ldots,T\})$ is the sampled diffusion step, $\epsilon\sim\mathcal{N}(0,I)$ is Gaussian noise, $\bar{\alpha}_\tau=\prod_{s=1}^{\tau}(1-\beta_s)$ is the cumulative signal-retention factor for the noise variance schedule $\{\beta_s\}_{s=1}^T$, and $\epsilon_W$ denotes the noise-prediction network. To mitigate catastrophic forgetting during sequential training of the diffusion generator, we consider two replay-free continual-learning methods:

%\begin{enumerate}
\begin{enumerate}[leftmargin=*,labelindent=0pt]
% \item \textbf{Elastic Weight Consolidation (EWC):} EWC adds a regularization term weighted by the Fisher information matrix, which is often approximated by a diagonal matrix whose entries are estimated using squared gradients. This regularization penalizes deviations of parameters deemed important for previously learned tasks. Algorithm~\ref{alg:GRAIL_generator_ewc} outlines the training of the diffusion model using EWC. At the end of each generator training session $t$, the memory module, consisting of the checkpoints of the diffusion models from previous sessions and their corresponding Fisher matrices,
% \[
% \mathcal{M}=\{(W_i^{\mathrm{diff}},F_i)\}_{i<t},
% \]
% is updated to include $(W_t^{\mathrm{diff}},F_t)$.

\item \textbf{Elastic Weight Consolidation (EWC):}
EWC penalizes changes to generator parameters deemed important for previously learned classes. At incremental session $t$, the generator is trained by minimizing
\begin{equation}
\mathcal{L}_{\mathrm{EWC}}^{(t)}(W)
=
\mathcal{L}_{\mathrm{diff}}^{(t)}(W)
+
\frac{\lambda_{\mathrm{EWC}}}{2}
\sum_{i<t}\sum_j
F_{i,j}(W_j-W_{i,j}^{\mathrm{diff}})^2,
\end{equation}
where $j$ is the index of an individual scalar parameter, and
\begin{equation}
\mathcal{L}_{\mathrm{diff}}^{(t)}(W)
=
\frac{1}{|\mathcal{D}_t|}
\sum_{(x_0,y)\in\mathcal{D}_t}
\ell_{\mathrm{diff}}(W;x_0,y)
\end{equation}
is the average diffusion loss for the current session, $W_i^{\mathrm{diff}}$ denotes the generator parameters after session $i$, and $F_{i,j}$ is a parameter-importance weight estimated from squared gradients of the diffusion loss on $\mathcal{D}_i$.

% \item \textbf{Gradient Projection Memory (GPM):} GPM projects the gradients of the current incremental session onto the residual gradient space orthogonal to the core gradient subspace associated with previously learned tasks. It exploits the fact that a basis for this subspace can be obtained from the input activations of linear, convolutional, and attention layers. Algorithm~\ref{alg:gpm_generator} summarizes the training of the diffusion model using GPM. At the end of session $t$, the memory module $\mathcal{M}$, consisting of the basis matrices from previous sessions, $\{M^j\}_{j<t}$, is updated to include $M^t$. The basis matrix $M^t$ is obtained through a low-rank approximation of the input activations corresponding to a small batch of samples.

\item \textbf{Gradient Projection Memory (GPM):}
GPM mitigates catastrophic forgetting by projecting parameter gradients onto subspaces orthogonal to the input-activation subspaces associated with previous sessions. For layer $j$, let $G_j$ denote the weight-gradient matrix and $M_j$ an orthonormal basis for the protected input-activation subspace. The gradient is projected as
\begin{equation}
G_j \leftarrow G_j(I-M_jM_j^\top).
\end{equation}
After each session, the protected basis is augmented with new directions obtained by applying singular value decomposition to the current activations after removing their projections onto the existing basis. The number of retained directions is determined by the energy threshold $\epsilon_{\mathrm{th}}$.

\end{enumerate}

Compared with denoising diffusion probabilistic models (DDPMs) \cite{ho2020denoising}, denoising diffusion implicit models (DDIMs) \cite{song2021denoising} allow sampling with fewer reverse-diffusion steps while using the same training objective, thus reducing the computational cost of generative replay. Let $\tau$ and $s<\tau$ denote consecutive steps in the selected reverse-sampling schedule, which need not be consecutive diffusion steps. The DDIM update is given by

\begin{align}
\hat{x}_0 &=
\frac{x_\tau-\sqrt{1-\bar{\alpha}_\tau}\,
\epsilon_W(x_\tau,\tau,y)}
{\sqrt{\bar{\alpha}_\tau}}, \label{eq:pred_x0}\\
x_s &= \sqrt{\bar{\alpha}_s}\,\hat{x}_0
+\sqrt{1-\bar{\alpha}_s-\sigma_{\tau,s}^2}\,
\epsilon_W(x_\tau,\tau,y) \nonumber\\
&\quad+\sigma_{\tau,s}z,
\label{eq:ddim_sampling}
\end{align}
where $z\sim\mathcal{N}(0,I)$ and
\begin{equation}
\sigma_{\tau,s}=\eta
\sqrt{\frac{1-\bar{\alpha}_s}{1-\bar{\alpha}_\tau}}
\sqrt{1-\frac{\bar{\alpha}_\tau}{\bar{\alpha}_s}}.
\end{equation}
Here, $\bar{\alpha}_0=1$, and $\eta$ controls the stochasticity of sampling. Setting $\eta=0$ yields deterministic sampling, while $\eta=1$ recovers the DDPM posterior-variance sampling rule when consecutive diffusion steps are used.

For the diffusion generator, we adopt the 1-D class-conditional U-Net architecture from \cite{Sigdiff}, consisting of residual convolutional blocks with self-attention. When employing GPM, we remove the biases in convolutional, linear, and attention layers, as well as the affine parameters of group normalization layers, since their updates are not directly constrained by the activation-based gradient projection. For the DeepSig experiments, we additionally condition the diffusion generator on the SNR, which serves as an additional input to the noise-prediction network. For classification, we use the 1-D convolutional neural network from our prior work \cite{prismamcflics}.

\section{Experiments}

We evaluate GRAIL-AMC on simulated and real-world wireless signals for modulation classification. We compare its performance against five continual-learning baselines and two generator-training ablations:

\begin{itemize}[leftmargin=*,labelindent=0pt]

\item \textbf{Sequential Fine-Tuning (SFT):}
The classifier is trained sequentially on newly introduced classes without any mechanism to mitigate catastrophic forgetting.

\item \textbf{Elastic Weight Consolidation (EWC):}
The classifier is trained using EWC \cite{doi:10.1073/pnas.1611835114} without generative replay.

\item \textbf{Replay and Soft Distillation (RSD-AMC):}
An adaptation of the replay-based class-incremental framework for AMC proposed in \cite{yang2020modulation}.

\item \textbf{PRISM-AMC:}
Our prior work \cite{prismamcflics}, which employs GPM \cite{sahagradient} to mitigate catastrophic forgetting in the classifier without replaying historical samples.

\item \textbf{PASS-Net:}
A few-shot class-incremental learning method \cite{Passnet} with pseudo-classes and stochastic AMC classifiers.

\item \textbf{Generator training with SFT:}
An ablation of GRAIL-AMC in which the diffusion generator is updated through sequential fine-tuning without mechanisms to mitigate catastrophic forgetting.

\textbf{Generator training with synthetic recall:}
An ablation in which the diffusion generator is trained using synthetic samples from previously encountered classes together with real samples from the current session. The network architectures, initialization, and classifier training procedure are identical to those used in GRAIL-AMC.

\end{itemize}

All methods except PASS-Net use the same classifier architecture as GRAIL-AMC. For PASS-Net, we retain its original architecture to ensure a faithful implementation.

\subsection{Results on the MIGOU Dataset}

We first evaluate GRAIL-AMC on the MIGOU dataset~\cite{utrilla2019migou}, which contains over-the-air I/Q measurements of 11 modulation classes (e.g., AM, FM, QAM, and PSK). The signals were transmitted using a USRP B210 and recorded at distances of 1\,m and 6\,m, corresponding to average SNRs of 37\,dB and 22\,dB, respectively. Each example consists of an observation window of $N=128$ complex I/Q samples. Our training set contains $350{,}000$ examples per class, while the validation and test sets contain $3{,}500$ and $7{,}000$ examples per class, respectively.

We investigate four class-incremental protocols that differ in the number of sessions, the number of classes introduced per session, and the order of encountering modulation classes.

\begin{itemize}[leftmargin=*,labelindent=0pt]

\item \textbf{Setting 1 (7+2+2):}
The initial session contains BPSK, QPSK, 8PSK, PAM4, WBFM, QAM16, and GFSK. The second session introduces QAM64 and CPFSK, and the third introduces AM-DSB and AM-SSB.

\item \textbf{Setting 2 (5+2+2+2):}
The initial session contains BPSK, QPSK, 8PSK, PAM4, and WBFM. The subsequent three sessions introduce QAM16 and QAM64, GFSK and CPFSK, and AM-DSB and AM-SSB, respectively.

\item \textbf{Setting 3 (3+2+2+2+2):}
The initial session contains BPSK, QPSK, and 8PSK. The subsequent four sessions introduce PAM4 and QAM16, QAM64 and GFSK, CPFSK and WBFM, and AM-DSB and AM-SSB, respectively.

\item \textbf{Setting 4 (7+1+1+1+1):}
The initial session contains QPSK, 8PSK, PAM4, WBFM, QAM16, QAM64, and AM-SSB. The subsequent four sessions introduce GFSK, CPFSK, BPSK, and AM-DSB, respectively.

\end{itemize}

We employ a normalized cosine noise schedule with $T=100$ diffusion steps and train the generator for $30$ epochs per session using a batch size of $256$. For the EWC-based variant, we use the Adam optimizer in all sessions. For the GPM-based variant, we use Adam during the initial session and switch to stochastic gradient descent (SGD) with momentum in subsequent sessions to preserve the orthogonality of the projected gradients to the protected activation subspaces. The CNN classifier is trained using the same configuration as in PRISM-AMC, except that knowledge of previously encountered classes is retained through generative replay rather than gradient projection. In each incremental session, we generate $N_r=192{,}000$ synthetic examples per previously encountered class and combine them with the current training dataset.

DDIM sampling is performed using $25$ reverse-diffusion steps, with the stochasticity parameter set to $\eta=0.5$ for the EWC-based variant and $\eta=0.9$ for the GPM-based variant. For EWC, we set the regularization coefficient to $\lambda_{\mathrm{EWC}}=32{,}000{,}000$. For GPM, the energy threshold $\epsilon_{\mathrm{th}}$ is initialized to $0.99$ and increased by $0.001$ after each incremental session. We also evaluate both variants using DDPM sampling with $100$ reverse-diffusion steps to assess the trade-off between sampling cost and classification accuracy.

\begin{table}[!htbp]
\centering
\caption{Final average classification accuracy (\%) on MIGOU
under four single-head 11-way class-incremental settings.
The joint-training baseline achieves 83.79\%.}
\label{tab:grailmigou_11way_perclass_all}
\footnotesize
\renewcommand{\arraystretch}{0.95}
\resizebox{\columnwidth}{!}{
\begin{tabular}{lcccc}
\hline
Method & S1 & S2 & S3 & S4 \\
\hline
SFT
 & 30.99 & 20.83 & 25.24 & 23.00 \\
EWC
 & 50.75 & 27.07 & 27.32 & 34.74 \\
RSD-AMC
 & 52.67 & 15.08 & 23.58 & 45.65 \\
PASS-Net
 & 43.03 & 32.81 & 21.06 & 47.38 \\
PRISM-AMC
 & 70.84 & 53.88 & 53.38 & 71.56 \\
\hline
Generator SFT
 & 25.64 & 10.73 & 11.32 & 14.06 \\
Generator synthetic recall
 & 71.25 & 69.67 & 62.51 & 55.49 \\
\hline
GRAIL-AMC (EWC+DDPM)
 & \textbf{82.71} & 82.24 & \textbf{79.28} & \textbf{85.17} \\
GRAIL-AMC (EWC+DDIM)
 & 79.19 & \textbf{82.66} & 77.45 & 83.44 \\
GRAIL-AMC (GPM+DDPM)
 & 80.53 & 74.23 & 52.26 & 79.15 \\
GRAIL-AMC (GPM+DDIM)
 & 78.45 & 74.35 & 46.61 & 80.21 \\
\hline
\end{tabular}}
\end{table}

Table~\ref{tab:grailmigou_11way_perclass_all} reports the final classification accuracy across the four class-incremental settings. GRAIL-AMC with EWC outperforms all competing continual-learning methods in each of the four settings, with improvements over PRISM-AMC of up to $28.78$ percentage points. Furthermore, the best-performing GRAIL-AMC variant in each setting achieves accuracy within $4.51$ percentage points of the joint-training baseline, despite having no access to historical training samples. Sequential fine-tuning of the diffusion generator results in weak classification accuracy across all four settings, highlighting the importance of mitigating catastrophic forgetting in the generator. While training the generator with synthetic recall substantially improves performance over sequential fine-tuning, it is consistently outperformed by GRAIL-AMC with EWC. These results demonstrate the effectiveness of preserving the generative memory without replay during generator training.

Among the two replay-free mechanisms for generator training, EWC consistently achieves higher classification accuracy than GPM on MIGOU. The difference is particularly pronounced in Setting 3, suggesting that the effectiveness of generator preservation depends on the incremental learning protocol. Comparing the two sampling strategies for the EWC-based variant, DDIM achieves classification accuracy within $3.52$ percentage points of DDPM across all four settings, while requiring only one-quarter of the reverse-diffusion steps. This illustrates the trade-off between classification accuracy and the computational cost of generating replay samples.

We further investigate the sensitivity of GRAIL-AMC to key hyperparameters under Setting 2. Table~\ref{tab:grailmigou_hyperparameters}(a) reports the classification accuracy obtained by varying the DDIM stochasticity parameter $\eta$. The EWC-based variant achieves its highest accuracy at $\eta=0.5$, while the GPM-based variant exhibits relatively little sensitivity to $\eta$ over the considered range. These results suggest that the performance of GRAIL-AMC is reasonably robust to the choice of sampling stochasticity.

Table~\ref{tab:grailmigou_hyperparameters}(b) illustrates the effect of the GPM energy threshold $\epsilon_{\mathrm{th}}$ when employing DDIM sampling. Increasing the threshold from $0.85$ to $0.99$ improves classification accuracy from $63.48\%$ to $74.25\%$. A higher energy threshold retains more directions in the protected activation subspaces, reducing interference with previously acquired knowledge at the expense of restricting the parameter updates available for learning new classes. The results indicate that stronger preservation of previously acquired knowledge is beneficial under the considered incremental learning protocol.

\begin{table}[!htbp]
\centering
\caption{Effect of hyperparameters on final classification
accuracy (\%) on MIGOU under Setting 2.}
\label{tab:grailmigou_hyperparameters}
\footnotesize
\setlength{\tabcolsep}{4pt}
\renewcommand{\arraystretch}{1}

\begin{tabular}[t]{ccc}
\multicolumn{3}{c}{(a) DDIM stochasticity} \\
\hline
$\eta$ & EWC & GPM \\
\hline
0.10 & 81.48 & 73.49 \\
0.25 & 81.30 & 73.74 \\
0.50 & \textbf{82.66} & 73.90 \\
0.75 & 81.57 & 73.99 \\
0.90 & 80.91 & \textbf{74.35} \\
\hline
\end{tabular}
\hspace{20pt}%
\begin{tabular}[t]{cc}
\multicolumn{2}{c}{(b) GPM threshold} \\
\hline
$\epsilon_{\mathrm{th}}$ & Accuracy \\
\hline
0.85 & 63.48 \\
0.90 & 67.38 \\
0.95 & 69.05 \\
0.97 & 73.57 \\
0.99 & \textbf{74.25} \\
\hline
\end{tabular}
\end{table}

\subsection{Results on DeepSig 2018.01A Dataset}

We further evaluate GRAIL-AMC on the DeepSig 2018.01A dataset~\cite{deepsig2018}, which contains 24 digital and analog modulation classes at SNRs ranging from $-20$\,dB to $30$\,dB in $2$\,dB increments. Each example consists of an observation window of $N=1024$ complex I/Q samples, with $4{,}096$ examples available for each modulation class and SNR combination.

We investigate two class-incremental protocols:

\begin{itemize}[leftmargin=*,labelindent=0pt]

\item \textbf{Setting 1 (16+2+2+2+2):}
The initial session contains 16 modulation classes. The subsequent four sessions introduce 16PSK and 32PSK, 16APSK and 64APSK, 256QAM and AM-DSB-WC, and AM-DSB-SC and OQPSK, respectively.

\item \textbf{Setting 2 (18+2+2+2):}
The initial session contains 18 modulation classes. The subsequent three sessions introduce 16PSK and 32PSK, 16APSK and 64APSK, and AM-DSB-WC and OQPSK, respectively.

\end{itemize}

The training set contains $85{,}000$ examples per class, with the remaining examples partitioned equally between the validation and test sets. Unlike in the MIGOU experiments, the diffusion generator is conditioned on both the modulation class and SNR. Generator training and synthetic sample generation are restricted to non-negative SNRs. All other experimental settings and hyperparameters are the same as those used in the MIGOU experiments.

\begin{figure}[!htbp]
    \centering
    \includegraphics[width=\columnwidth]
    {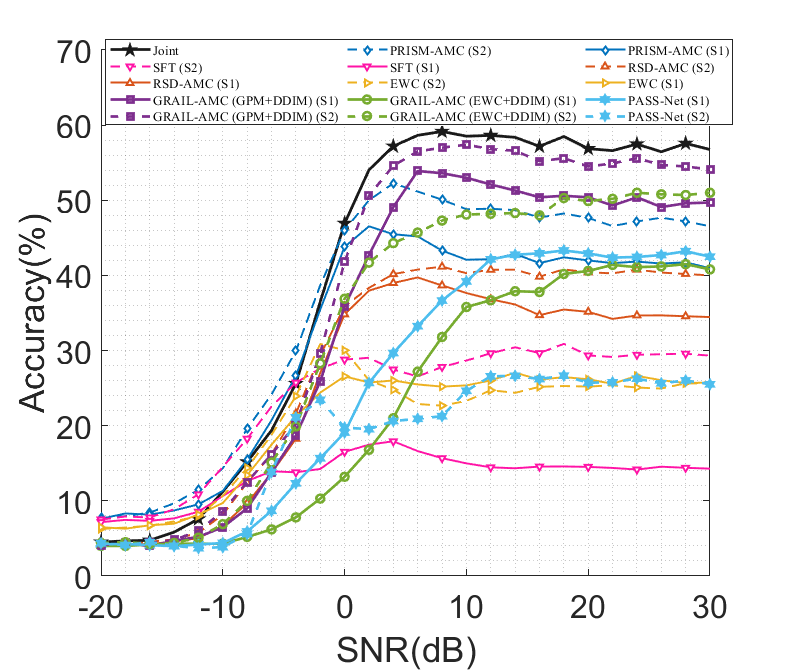}
    \caption{Classification accuracy as a function of SNR on the DeepSig 2018.01A dataset under two single-head 24-class incremental learning settings.}
    \label{fig:deepsig_CI}
\end{figure}

Fig.~\ref{fig:deepsig_CI} shows the classification accuracy as a function of SNR for the two class-incremental settings. GRAIL-AMC with GPM outperforms the competing continual-learning methods in both settings at moderate to high SNRs, approaching the joint-training baseline, particularly in Setting 2. 

Interestingly, while the EWC-based variant of GRAIL-AMC achieves higher classification accuracy on MIGOU, the opposite is observed on DeepSig. These results suggest that the relative effectiveness of the two generator-preservation mechanisms may depend on the dataset and training configuration. Nevertheless, on both datasets, substantial improvements in classification accuracy can be achieved by combining replay-free continual learning of the diffusion generator with generative replay for classifier training.

\subsection{Computational Complexity}

The improved classification performance of GRAIL-AMC comes at additional computational cost during incremental learning due to training the diffusion generator and generating synthetic replay samples. However, as shown below, employing GPM or EWC to preserve the generator reduces per-epoch training time relative to training with synthetic recall.

Consider Setting 1 of the MIGOU dataset, with experiments conducted on AMD Instinct MI50/MI60 (gfx906) GPUs. Sequential fine-tuning of the generator requires an average of $1921.05$, $518.98$, and $646.78$ seconds per epoch for Sessions 1, 2, and 3, respectively. Training the generator with GPM requires $1918.99$, $596.93$, and $706.92$ seconds per epoch, while training with EWC requires $1918.57$, $616.10$, and $796.33$ seconds per epoch, respectively. Relative to sequential fine-tuning, GPM introduces a per-epoch computational overhead of $15.0\%$ and $9.3\%$ in Sessions 2 and 3, respectively, while EWC introduces an overhead of $18.7\%$ and $23.1\%$. In contrast, training the generator using synthetic recall requires $1679.00$, $1394.47$, and $1682.21$ seconds per epoch across the three sessions, resulting in substantially higher per-epoch training times in Sessions 2 and 3 than either GPM or EWC.

The computational cost of generating synthetic replay samples can be reduced by employing DDIM sampling. As demonstrated in Table~\ref{tab:grailmigou_11way_perclass_all}, DDIM achieves classification accuracy comparable to that obtained with DDPM for the EWC-based variant while requiring only 25 rather than 100 reverse-diffusion steps.

Importantly, the additional computational cost of GRAIL-AMC is restricted to incremental learning. At inference time, only the classifier is employed, and no diffusion-based sample generation is required. Since GRAIL-AMC uses the same classifier architecture as PRISM-AMC, the two methods have identical computational complexity at inference time.

\section{Conclusion}

We presented GRAIL-AMC, a diffusion-based generative-replay framework for class-incremental AMC that avoids retaining raw historical signal samples. By employing EWC or GPM to mitigate catastrophic forgetting in the diffusion generator, GRAIL-AMC restricts generative replay to classifier training. Experiments on the MIGOU and DeepSig datasets demonstrated substantial improvements over existing continual-learning methods, with classification accuracy approaching that of joint training. These improvements are achieved without introducing additional computational complexity at inference time. Future work will focus on theoretical analysis of the proposed framework and its extension to domain-incremental settings, in which successive sessions introduce changes in channel conditions rather than new modulation classes.

\footnotesize

\bibliographystyle{IEEEbib}
\bibliography{refs}
\vfill

\end{document}